# General-purpose LLMs outperform protein foundation models in designing protein circular permutation

**Yikun Zhang[1,2] & Kaiyi Jiang[3,4,5,†]**

[1] Khoury College of Computer Sciences, Northeastern University, Boston, MA, 02115, USA
[2] Broad Institute of MIT and Harvard, Cambridge, MA, 02142, USA
[3] Omenn-Darling Bioengineering Institute, Princeton University, Princeton, NJ, 08540, USA
[4] Princeton Language and Intelligence, Princeton University, Princeton, NJ, 08544, USA
[5] Rutgers Cancer Institute, New Brunswick, NJ, 08901, USA
[†]Correspondence to: Kaiyi Jiang (kaiyi.jiang@princeton.edu)

## Abstract

General-purpose large language models (LLMs) have shown emerging capabilities in protein design, yet their utility remains unclear for tasks where specialized protein models already excel. Here, we ask whether general-purpose LLMs can outperform specialized models on a protein design task that remains challenging for existing approaches. We examined a protein circular permutation task, which requires identifying positions at which new termini can be introduced while preserving protein function. Across 527 experimentally characterized sites in nine proteins, we systematically evaluate SplitSeek-Pro, a state-of-the-art customized predictor of circular permutation sites, alongside AlphaFold 3, ESMFold2 and predictors trained on protein language model embeddings. Structure prediction models frequently recover native-like structures for nonfunctional variants, while specialized predictors show substantial variation in performance across proteins and evaluation metrics. We then benchmark 21 configurations of general-purpose LLMs from the Claude, GPT and Gemini families across nine evaluation settings. Among 210 benchmark entries, GPT-6.3-astra achieves the best average rank across four evaluation metrics, outperforming all specialized predictors in the overall ranking. These findings suggest that general-purpose LLMs may offer advantages in protein design tasks that remain challenging for specialized biological models.

## 1 Introduction

The rise of general purpose large language models (LLMs) has greatly impacted the broader science community by demonstrating surprisingly high zero-shot success in domain specific tasks. Now, there is an exponentially growing interest to establish LLM’s ability in biology and medicine with an initial focus on protein folding and design given the abundance of data and success of domain specific AI models like AlphaFold which has revolutionized the entire field [1–3]. With this goal in mind, recently there have been a few efforts to utilize LLM directly for protein folding and design tasks with varying degrees of success [4–7]. These recent works point to a fact that as protein related data are increasingly being incorporated during the pretraining or posttraining phase of the frontier LLMs, they start to show emerging ability to perform tasks of interest including binder design and protein structure prediction. However, it is worth noting that these models still do not outperform domain specific deep learning models like AlphaFold [1] and ESM [8] even with orders of magnitude higher parameter counts and ingestion of knowledge through various research papers. Thus, it is hard to justify the utility of calling such trillion parameter models for tasks where a smaller domain specific model excels.

With this context in mind, we set out to ask a different question: in what protein tasks do domain specific models fail? In such a case, it will be interesting to test general purpose LLMs and ask if their general intelligence would improve the success rates. Here, we report a protein circular permutation task where the goal is to predict at which amino acid can one cut the protein and link its original N-terminal after its C-terminal to retain its function. This is an important protein design task with great utility in engineering various proteins including genome editors like CRISPR/Cas9. Thus, there have been previous efforts to train deep learning models specifically for this problem alone like SplitSeek-Pro [9]. To the best of our knowledge, we report one of the first cases where general purpose LLM beats both problem specific solutions and general biological foundation models like AlphaFold [1] and ESM [8]. This sets an interesting direction for the future of general purpose LLM in accelerating biology research.

# 2 Task and scope of the evaluation

We consider a protein for which a set of circular permutations has been tested experimentally. Each variant joins the original termini and introduces a new pair elsewhere in the chain [10]. Given the parent protein and the tested positions, the task is to rank positions by the likelihood that the corresponding variant retains function. We use *permissive* to denote a positive result in the original assay. The assay measures a property such as fluorescence or catalytic activity. It does not directly measure folding.

## 2.1 Evaluation data and metrics

We use nine datasets from Wang et al. [9]. Of 527 sites, 177 are permissive and 350 are nonpermissive. Old Yellow Enzyme 1 (OYE1) contributes 398 sites. The other eight proteins contribute between 5 and 29 sites each (Table S1). We therefore score each protein separately and average the nine scores with equal weight.

**AUROC** is the fraction of positive–negative site pairs ranked correctly, with half credit for ties.

**Top-5 enrichment** is the fraction of permissive sites among the five highest-ranked sites divided by the fraction among all tested sites in that protein.

**AP lift** is average precision (AP) divided by the same baseline fraction. AP averages precision across score thresholds, weighting each value by the increase in recall.

**Spearman’s ρ** measures the rank correlation between site scores and binary assay labels. A positive value means that permissive sites tend to score higher.

**Mean rank** is the average of the four ranks. Higher scores and a lower mean rank indicate better performance.

# 3 Performance of specialized predictors

## 3.1 SplitSeek and secondary structure

We fit a predictor to the output of SplitSeek-Pro [9] on eight proteins and evaluate it on the ninth, rotating the held-out protein. This baseline, referred to as SplitSeek below, achieves a mean AUROC of 0.650. Performance ranges from 0.333 on superfolder GFP to 0.890 on cutinase.

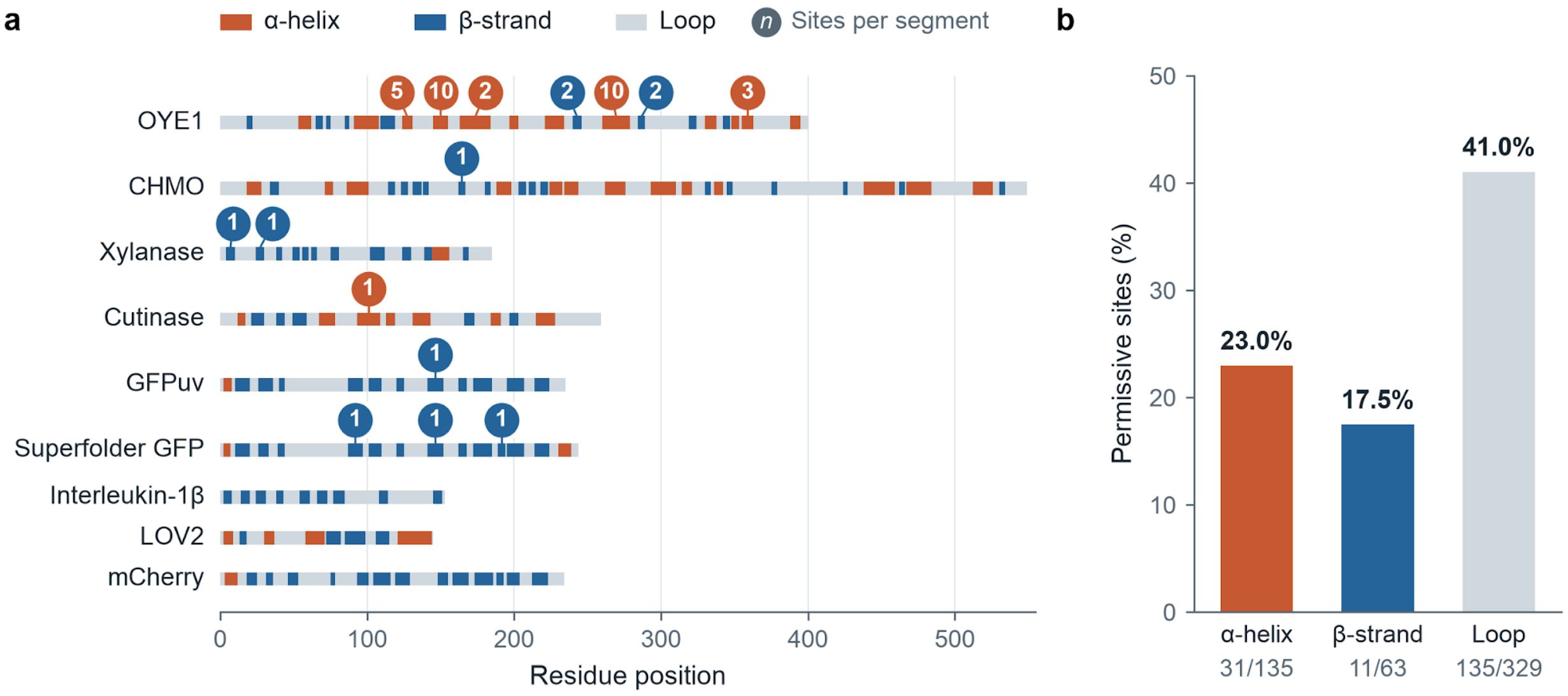

**Figure 1. Functional circular permutations within secondary structure elements. a,** Numbers indicate how many permissive sites occur in each of 15 helices or β-strands across the nine proteins. **b,** Fraction of tested positions that are permissive in each structural class. Counts pool sites across proteins.

Loops have the highest positive fraction, but a loop-only filter would discard 42 of 177 permissive sites and retain 194 of 350 negatives (Figure 1). In superfolder GFP alone, three distinct β-strands each contain a permissive site. Loop membership yields a mean AUROC of 0.534.

## 3.2 Structure prediction and folding confidence

We next ask whether predicting the structure of the permuted chain helps distinguish functional variants. We compare AlphaFold 3 (AF3) [11] and ESMFold2 [12] predictions to two references, a prediction of the intact protein and its experimental structure. We vary the multiple sequence alignment (MSA) across three conditions. Across all 12 comparisons, mean AUROC for structural similarity ranges from 0.47 to 0.54 (Figure 2a).

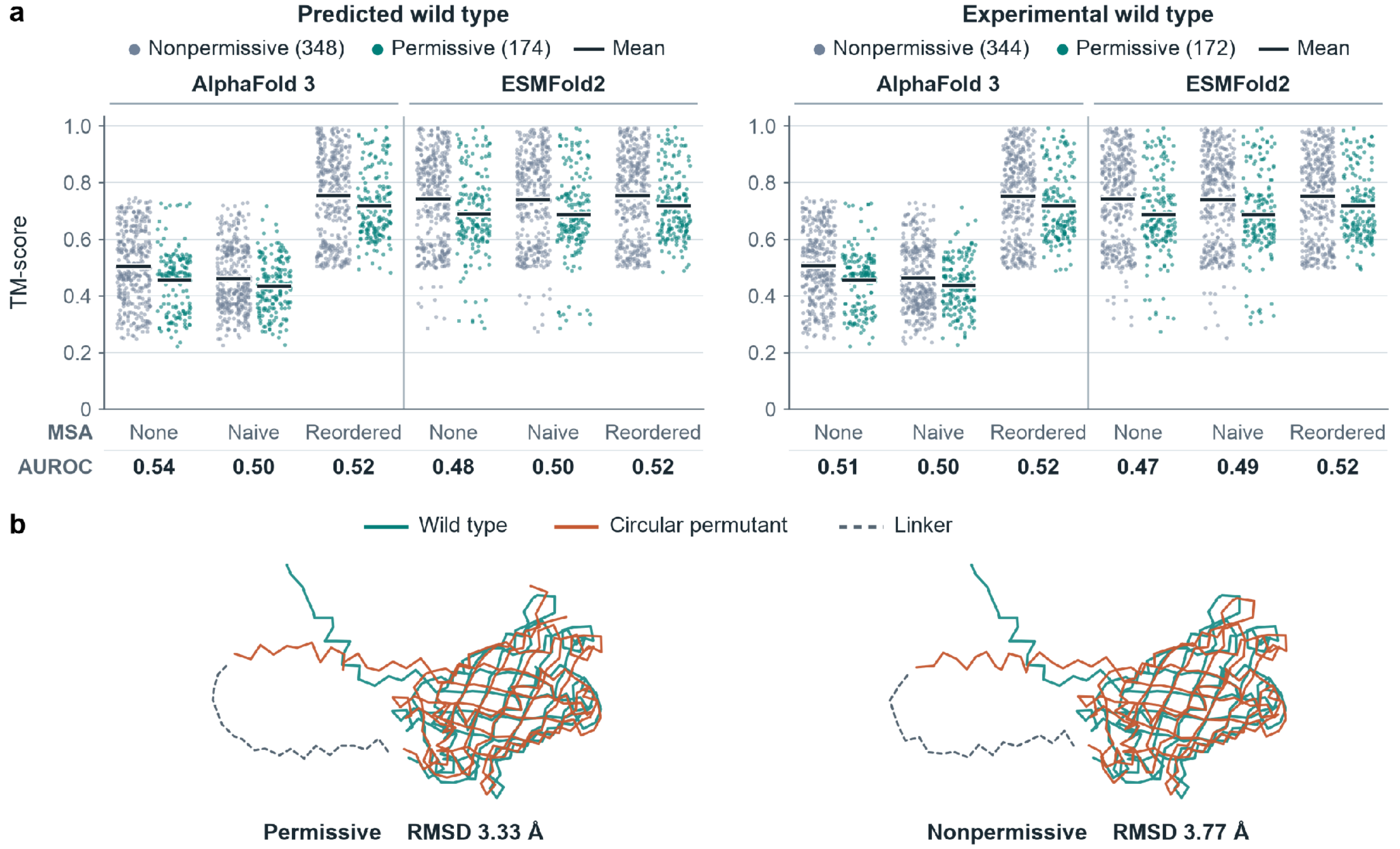

**Figure 2. Structural similarity to the intact protein.** **a,** TM-scores against predicted and experimental wild-type references for 522 and 516 variants, respectively. Lines denote group means. AUROCs are averaged over proteins. **b,** Wild-type superfolder GFP (PDB 2B3P) overlaid with predicted structures of two circular permutants. The dashed linker is excluded from the $C\alpha$ RMSD.

Reordering the MSA increases the similarity of AF3 predictions to the wild type in both assay classes. For example, the two superfolder GFP predictions in Figure 2b have $C\alpha$ RMSDs of 3.33 Å and 3.77 Å. Only the first variant retained function. The predicted structure of a nonfunctional variant can thus resemble the wild type even when the assay result is negative.

Folding confidence provides little additional discrimination. Across 20 structural and confidence measures, the median mean AUROC is 0.502 and the maximum is 0.575. Coverage varies from four to eight proteins per measure (Tables S3 and S4).

## 3.3 Protein language models

We evaluate 35 predictors fitted to protein language model embeddings. The median AUROC is 0.616. CARP-640M [13] achieves 0.790, the highest AUROC in the evaluation, but only 1.15× top-five enrichment. Even the highest enrichment in this group (1.44×) falls below SplitSeek (1.52×). In light of the low success rate seen with both problem specific solutions and general domain specific foundation models, we therefore ask whether general-purpose language models can improve either ranking across all sites or selection of a small set of candidates.

# 4 Language model evaluation

## 4.1 Models and evaluation settings

We evaluate 21 model and reasoning-effort configurations from the Claude, GPT and Gemini families. A configuration contributes one entry for each setting in which it completes the evaluation. We obtain 90 direct-scoring entries and 60 program-based entries. Together with 60 fitted predictors, these give 210 entries.

**Direct scoring.** Six Claude, eight GPT and four Gemini configurations each return one score per site without assay labels. IDs denote the protein name and Protein Data Bank (PDB) identifier.

| Setting | Coordinates | Sequence | Name and PDB ID |
|---|---|---|---|
| $C\alpha$ only | $C\alpha$ atoms | No | No |
| $C\alpha$ + sequence | $C\alpha$ atoms | Yes | No |
| Backbone + sequence | Backbone atoms (N, $C\alpha$, C, O) | Yes | No |
| Heavy atoms + sequence | All non-hydrogen atoms | Yes | No |
| $C\alpha$ + IDs | $C\alpha$ atoms | No | Yes |

**Scoring programs.** Models write code to score sites from the sequence and backbone coordinates. Only the labeled settings provide assay results for the other eight proteins. We always withhold the target protein’s labels (Table S5).

| Setting | Labeled proteins | Max. rounds | Program generation |
|---|---|---|---|
| Unlabeled (standard) | None | 4 | Standard reasoning effort |
| Unlabeled (high effort) | None | 12 | Higher reasoning effort |
| Labeled (one pass) | 8 other proteins | 1 | Single submission |
| Labeled (revisions) | 8 other proteins | 12 | Revisions with execution feedback |

## 4.2 Evaluation procedure

We average three valid responses per scored run. For each metric in Section 2.1, we average scores across the nine proteins with equal weight and rank all 210 entries from highest to lowest. The entry with the lowest mean rank across the four metrics (9.8 in Table 1) ranks first overall. Section 7 describes label access and score orientation.

# 5 Results

## 5.1 Overall performance

GPT-6.3-astra with protein identifiers ranks first overall, followed by Gemini 4 Carbon Low with sequence and $C\alpha$ coordinates (Table 1). Both score well across the four metrics. CARP-640M leads on AUROC, AP lift and rank correlation. GPT-6.1-terra with all heavy atoms achieves the highest top-five enrichment, despite ranking 89th overall.

**Table 1. Selected entries from the overall ranking.**

| Rank | Model or feature | Setting | AUROC | Top-5 | AP lift | $\rho$ | Mean rank |
|---|---|---|---|---|---|---|---|
| 1 | GPT-6.3-astra | $C\alpha$ + IDs | 0.7722 | 1.374× | 1.724× | 0.4492 | **9.8** |
| 2 | Gemini 4 Carbon Low* | $C\alpha$ + sequence | 0.7424 | 1.383× | 1.727× | 0.3960 | 10.0 |
| 4 | Claude Fable 5.2 | $C\alpha$ + sequence | 0.6891 | 1.445× | 1.663× | 0.3138 | 13.8 |
| 9 | GPT-6.3-astra | Backbone + sequence | 0.7246 | 1.332× | 1.609× | 0.3676 | 20.0 |
| 13 | SplitSeek | Baseline | 0.6503 | 1.522× | 1.644× | 0.2543 | 23.0 |
| 22 | CARP-640M | Baseline | **0.7904** | 1.148× | **1.782×** | **0.4836** | 33.2 |
| 89 | GPT-6.1-terra | Heavy atoms + sequence | 0.5858 | **1.602×** | 1.426× | 0.1484 | 91.0 |

The table includes the highest-ranked entry from each LLM family, the highest-AUROC LLM given the backbone and sequence, SplitSeek and the individual metric leaders. Top-5 denotes enrichment and $\rho$ denotes Spearman’s rank correlation (Section 2.1). The complete top ten appear in Table S6. *Gemini names identify requested configurations. The serving model could not be verified.

The highest-ranked entry uses identifiers. To compare models given the same information, we next restrict attention to sequence and backbone coordinates without identifiers.

## 5.2 Results with a common input

Given the backbone and sequence, eight of 18 configurations exceed SplitSeek on AUROC. The median is 0.635 and the highest is 0.725, compared with 0.650 for SplitSeek. None of the 18 matches SplitSeek on top-five enrichment. Across all 150 LLM entries, only one exceeds it (Figure 3a).

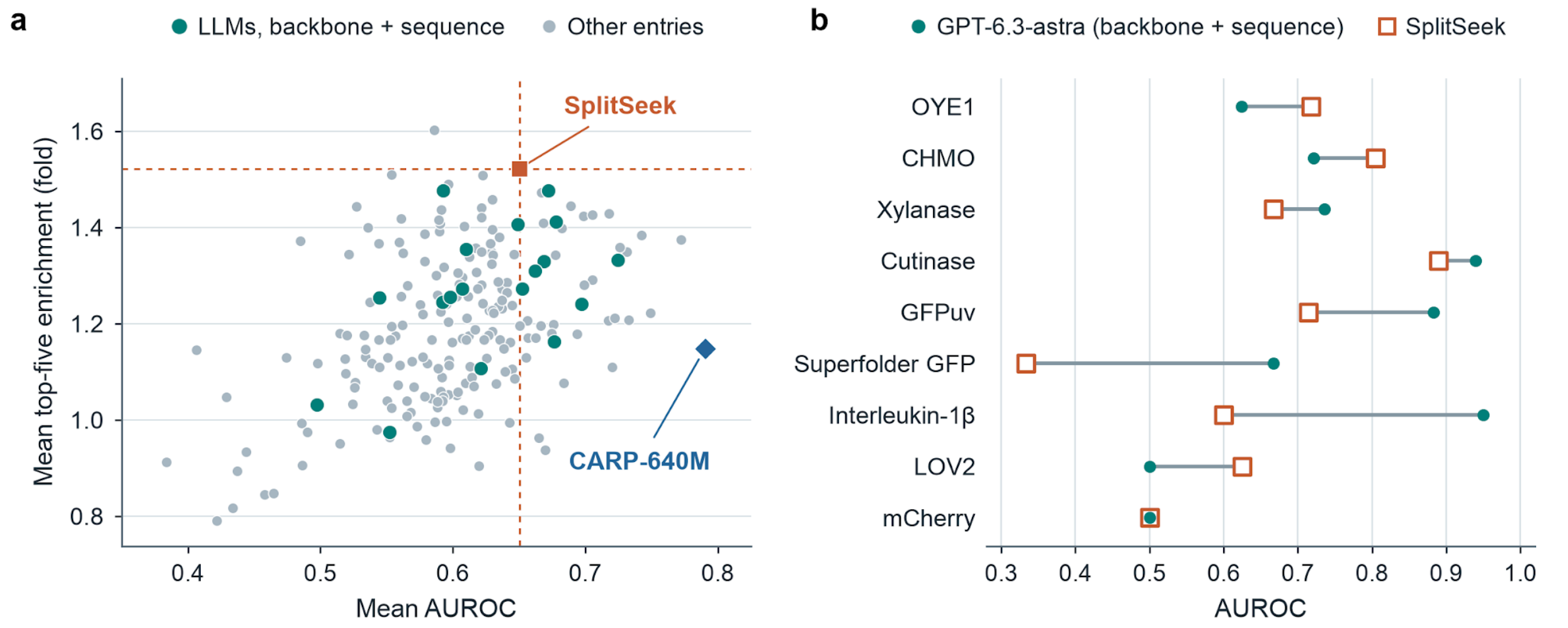

**Figure 3. Overall and per-protein performance. a,** AUROC versus top-five enrichment for all 210 entries. Teal points show LLMs given the backbone and sequence. The dashed guides mark SplitSeek and the blue diamond marks CARP-640M. **b,** Within each protein, we compare SplitSeek with GPT-6.3-astra given the backbone and sequence.

## 5.3 Performance by protein

Given the backbone and sequence, GPT-6.3-astra leads SplitSeek on five proteins, ties on one and trails on three. Its two largest gains occur on superfolder GFP and interleukin-1β (Figure 3b). Together these datasets contain 23 sites. In a post hoc analysis excluding both proteins, mean AUROC is **0.701 for GPT-6.3-astra and 0.703 for SplitSeek**.

**Table 2. AUROC on each protein for four selected entries.**

| Protein | Sites | SplitSeek | CARP-640M | GPT (Backbone + sequence) | GPT ($C\alpha$ + IDs) |
| --- | --- | --- | --- | --- | --- |
| OYE1 | 398 | 0.718 | **0.735** | 0.624 | 0.611 |
| CHMO | 29 | **0.805** | 0.500 | 0.721 | 0.682 |
| Xylanase | 28 | 0.667 | **0.783** | 0.736 | 0.619 |
| Cutinase | 20 | 0.890 | **0.980** | 0.940 | 0.930 |
| GFPuv | 18 | 0.714 | 0.857 | **0.883** | **0.883** |
| Superfolder GFP | 14 | 0.333 | 0.625 | **0.667** | **0.667** |
| Interleukin-1β | 9 | 0.600 | 0.800 | **0.950** | 0.850 |
| LOV2 | 6 | 0.625 | **1.000** | 0.500 | 0.875 |
| mCherry | 5 | 0.500 | **0.833** | 0.500 | **0.833** |

Both GPT columns use GPT-6.3-astra. IDs denote the protein name and PDB identifier. Additional comparisons appear in Tables S7 and S8.

The best entry also varies with the target. On OYE1, Claude Fable 5.2 and CARP-640M both score 0.735. On cutinase, CARP-640M scores 0.980 and Gemini 4 Carbon Low scores 0.975. Tables S12–S20 give the eight highest-ranked entries for each protein.

### 5.4 Input representation and reasoning effort

Do additional coordinates improve ranking? Adding backbone atoms to the sequence and Cα input increases mean AUROC from 0.613 to 0.645 for GPT configurations and from 0.571 to 0.578 for Claude configurations. The corresponding mean for Gemini falls from 0.671 to 0.667. Adding side chains improves performance for only 6 of 18 configurations (Tables S9 and S10).

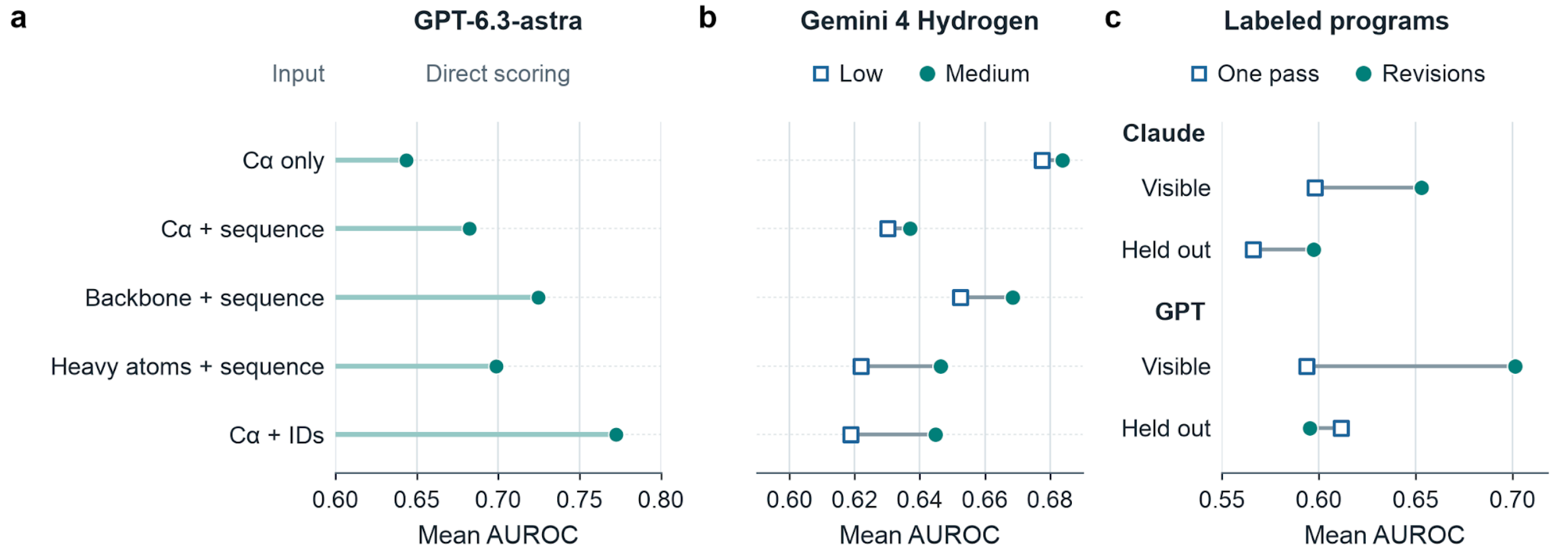

**Figure 4. Effects of input and feedback on mean AUROC.** **a,** GPT-6.3-astra across five direct-scoring settings. **b,** Gemini 4 Hydrogen at two requested reasoning efforts. **c,** Scores before and after program revision on the eight proteins with visible labels and the held-out ninth protein. Each comparison uses the same configurations in both conditions.

**Protein identifiers.** To isolate the effect of naming a protein, we hold the Cα coordinates fixed and compare Cα + IDs with Cα only. Providing the name and PDB identifier improves AUROC for 12 of 18 configurations. For GPT-6.3-astra, AUROC increases from 0.643 to 0.772. Providing the sequence instead raises it to 0.682 (Figure 4a). The identifier effect admits more than one explanation, including prior exposure to published results.

**Reasoning effort.** For Gemini 4 Hydrogen, the requested medium-effort configuration outperforms the low-effort configuration in each of the five settings, by 0.016 AUROC on average (Figure 4b). This is the only direct-scoring comparison with paired results at both effort levels.

## 6 Generalization of scoring programs

We test whether program revisions that improve performance on eight labeled proteins also help on a held-out protein. We compare a single submission with up to 12 rounds of revision for six Claude and eight GPT configurations. Both settings use the same labeled examples. During revision the model receives program output and errors, without a held-out score.

Mean AUROC on the eight visible proteins increases by 0.108 for GPT and 0.055 for Claude (Figure 4c). On the held-out protein, the corresponding changes are −0.016 and +0.031. The larger improvement on the visible proteins therefore occurs in the family whose held-out performance declines. We report the individual results and missing runs in Table S11.

# 7 Data leakage and limitations

## 7.1 Access to assay labels

We distinguish three ways that information about the correct answer could affect the evaluation. A model could read the target labels during a run, it could recall an assay result from training, or the evaluator could use labels to interpret a submitted score. Our controls address these possibilities to different extents.

**Direct access during evaluation.** We withhold the target protein’s labels from prompts and program inputs. In an early unlabeled batch at standard effort, an agent accessed a label column through its own shell. We excluded all 27 tool-using calls in that batch and reran them. None of those original calls contributes to the reported results. The submitted programs ran offline. Appendix A describes the checks on the input files and execution environment.

**Prior exposure.** The nine datasets are public. Omitting a protein name does not prevent identification from its sequence or structure. In one rejected response, Claude Opus 5.5 recognized a GFP-like fold and cited published permutation sites. This example establishes that recognition is possible. It does not tell us how often a retained answer relied on recall. We cannot rule out exposure during training.

**Use of labels in scoring.** After submission, the scorer uses the evaluation labels to select score direction. This choice raises the expected AUROC for random submissions to 0.515 in 40,000 trials. Seven of 150 language model entries exceed the reported multiple-comparison threshold of 0.7096. This test compares each entry with random scoring. It does not establish that an entry outperforms SplitSeek.

## 7.2 What the benchmark measures

A five-site budget covers 1.3% of OYE1 and every assayed position in mCherry. Every method therefore achieves exactly $1\times$ enrichment on mCherry. The two positives and three negatives in that dataset yield just six positive–negative pairs. Even perfect AUROC on this protein provides little information about performance on a new target.

Holding out one protein at a time separates fitting and evaluation for the predictors we train. It does not remove overlap with earlier model training. In particular, 33 sites carry a training-set flag in the original SplitSeek-Pro study [9]. We also lack independent confirmation of some serving model identities (Appendix A). We interpret the rankings as descriptive comparisons on this panel.

# 8 Conclusion

On our nine-protein circular permutation benchmark, a general-purpose LLM ranked ahead of the task-specific SplitSeek baseline and all 35 predictors trained on protein language model embeddings. Given the $C\alpha$ trace, protein name and PDB identifier, GPT-6.3-astra achieved the best average rank across four metrics among 210 entries. These findings point to a role for general-purpose LLMs in protein design when a native-like predicted fold is a poor indicator of retained function.

We do want to highlight that even with the higher overall success rate, in an experimental campaign where one has limited budget ($n=5$), we observe that SplitSeek can still achieve higher enrichment for functional variants than LLMs. In addition, we can not completely rule out the possibility of a recall in published assay results since in some settings, models received the protein identifiers despite our attempts to limit this behavior. In the future, a prospective comparison on unpublished protein circular permutation datasets, with the score direction and number of sites fixed in advance, would test whether LLMs can identify more functional variants for a given experimental budget.

Overall, this study highlights an example of a hard protein engineering task which domain specific models often yield poor success rate. There are numerous problems like this in both protein engineering and the broader biomedicine field, which still lack a robust model like AlphaFold. General purpose LLMs through pretraining on all past scientific knowledge could play an important role in aiding scientists to tackle these problems.

# A Evaluation details

## A.1 Dataset construction

We use the nine circular permutation datasets listed in Table S1 from Supplementary Data 1 of Wang et al. [9]. We retain the original binary assay labels and exclude the three-site dataset for 3FAP and the separate SpCas9 screen [14]. The latter accounts for 655 rows in the source workbook.

For the LOV2 domain, we retain the worksheet identifier 5DJT. The publication lists 5JDT [9]. The original structure file was unavailable to resolve this discrepancy. We use the benchmark’s secondary structure assignments for the counts in Figure 1.

## A.2 Structure comparisons and fitted predictors

We compare each predicted circular permutant with the predicted wild type and separately with the experimental wild-type structure. For each reference, we evaluate the template modeling score (TM-score) with no MSA, a naive MSA and a reordered MSA. The predicted reference set contains 174 positives and 348 negatives. The experimental reference set contains 172 positives and 344 negatives. Confidence measures include predicted TM-score (pTM) and predicted local distance difference test (pLDDT) scores.

We use ESMFold2, the name in the run tables and plots. Some underlying descriptions refer to ESMFold [8]. We could not independently verify the version. Table S4 retains the original readout names.

The 60 fitted predictors comprise 21 individual descriptors, 35 protein language model representations and four feature combinations. Different embedding layers count as separate representations. We fit one predictor per representation on eight proteins and evaluate on the ninth. The available summaries omit some estimator hyperparameters.

## A.3 Execution and model coverage

The two unlabeled settings allow up to four rounds at standard reasoning effort and up to 12 at high effort. In both labeled settings, the evaluator verifies that the files contain labels for exactly eight proteins and checks the payload for held-out answers. The evaluator tests network isolation and access restrictions on the label directory before each batch. These checks cover the submitted program. An agent writing the program may have separate tools. In the early unlabeled batch at standard effort described in Section 7.1, 27 of 30 calls used tools and failed the eligibility check.

The evaluation log contains 9,399 calls, including rejected attempts. Of 25 planned model and effort combinations, 21 yield at least one complete result. Without labels, 15 configurations complete the standard setting and 14 complete the high-effort setting. With labels, 14 complete the one-pass setting and 17 complete the revision setting. Gemini names refer to requested configurations. Six Claude entries are flagged for mixed routing. In the high-effort unlabeled setting, the evaluator sometimes treats exploratory output as a failed submission.

## A.4 Data availability

The experimental labels are available in Supplementary Data 1 of Wang et al. [9]. The interactive report provides all 210 entries. Tables S1–S20 contain the evaluation settings, scores and protein-specific rankings. The present report uses the recorded scores. Individual model responses and scoring code are not included.

# B Additional analyses

## B.1 Scoring and calibration

AUROC is the area under the receiver operating characteristic curve. A value of 0.5 corresponds to chance ordering. Both top-five enrichment and AP lift use the fraction of permissive sites in the same protein as their baseline. For example, if 20% of tested sites are permissive, two positives among the top five give a top-five enrichment of $0.40 / 0.20 = 2\times$. An AP of 0.30 on that protein gives an AP lift of $0.30 / 0.20 = 1.5\times$. A positive Spearman’s $\rho$ indicates that permissive sites tend to receive higher scores. We retain the original composite ranks because the displayed values are rounded.

The random submissions described in Section 7.1 use the same choice of score direction as the model evaluations. The reported Bonferroni threshold controls the family-wise error rate at 0.05 across 150 entries. Three of the seven entries above the threshold use the requested Gemini 4 Carbon Low configuration.

## B.2 Sensitivity to the protein panel

When GPT-6.3-astra receives the backbone and sequence, its two largest gains over SplitSeek occur on superfolder GFP (+0.334) and interleukin-1β (+0.350), using the rounded scores in Table 2. We remove these same two proteins from both means to assess their influence. We selected the proteins after observing the results.

GPT-6.3-astra achieves a higher mean AUROC with Cα + IDs than with Backbone + sequence, but scores no higher on seven proteins. The two increases occur on LOV2 (+0.375) and mCherry (+0.333). These settings differ in sequence and coordinate information. To isolate the effect of identifiers, we compare Cα + IDs with Cα only.

## B.3 Missing program evaluations

Only one Gemini configuration completes Unlabeled (standard). None completes Unlabeled (high effort) or Labeled (one pass). Three high-effort Gemini configurations complete Labeled (revisions). In that setting the log marks 8 of 27 attempts for GPT-6.3-astra and 1 of 27 for Claude Opus 5 as void. Attempt counts include unsuccessful calls. We compare revision with a single submission only for configurations that completed both conditions.

# C Supplementary tables

Tables S1–S4 describe the protein panel and specialized predictors. Tables S5–S11 give the evaluation settings, overall ranking and scores for individual configurations. Tables S12–S20 report the top eight entries for each protein. Ties are shown at the reported precision.

**Table S1. Experimental coverage and performance of the fitted SplitSeek baseline.**

| Protein | Sites | Positive | Negative | % positive | AUROC |
|---|---|---|---|---|---|
| Old Yellow Enzyme 1 (1OYA) | 398 | 115 | 283 | 28.9% | 0.718 |
| Cyclohexanone monooxygenase (6ER9) | 29 | 7 | 22 | 24.1% | 0.805 |
| Endo-1,4-β-xylanase (1HV1) | 28 | 18 | 10 | 64.3% | 0.667 |
| Cutinase (LCC-ICCG) | 20 | 10 | 10 | 50.0% | 0.890 |
| GFPuv (6IR7) | 18 | 7 | 11 | 38.9% | 0.714 |
| Superfolder GFP (2B3P) | 14 | 12 | 2 | 85.7% | 0.333 |
| Interleukin-1β (9ILB) | 9 | 4 | 5 | 44.4% | 0.600 |
| LOV2 domain (5DJT*) | 6 | 2 | 4 | 33.3% | 0.625 |
| mCherry (2H5Q) | 5 | 2 | 3 | 40.0% | 0.500 |
| All nine proteins | 527 | 177 | 350 | 33.6% | 0.650 |

AUROC is calculated within each protein. The final row gives total counts, the overall fraction positive and the mean of the nine AUROCs. *The workbook uses 5DJT for LOV2. The publication lists 5JDT [9].

**Table S2. Performance of the 60 fitted predictors by feature type.**

| Features | Models | Median AUROC | Best AUROC | Best top-5 |
|---|---|---|---|---|
| Single descriptor | 21 | 0.534 | 0.650 | 1.522× |
| Combined features | 4 | 0.566 | 0.579 | 1.329× |
| pLM embeddings | 35 | 0.616 | 0.790 | 1.443× |

Each column summarizes a separate endpoint. The best AUROC and best top-five enrichment in a row can come from different predictors. Each embedding layer was evaluated separately.

**Table S3. AUROC for TM-score against the predicted wild type.**

| Model | MSA | Per-protein mean | Pooled sites |
|---|---|---|---|
| AlphaFold 3 | None | 0.542 | 0.388 |
| AlphaFold 3 | Naive | 0.498 | 0.443 |
| AlphaFold 3 | Reordered | 0.521 | 0.429 |
| ESMFold2 | None | 0.476 | 0.410 |
| ESMFold2 | Naive | 0.498 | 0.411 |
| ESMFold2 | Reordered | 0.522 | 0.429 |

The two summaries use the same 522 sites. The mean compares positions within each protein before averaging. Pooling also compares positions across proteins.

**Table S4. Discrimination by folding confidence and structural similarity.**

| Readout in source | Proteins | Mean AUROC | Pooled AUROC |
|---|---|---|---|
| esm2 reorder ptm | 8 | 0.575 | 0.386 |
| esm2 nomsa ptm | 4 | 0.556 | 0.350 |
| esm2 nomsa plddt | 4 | 0.531 | 0.305 |
| tm to wt | 8 | 0.522 | 0.429 |
| rmsd to wt | 8 | 0.522 | 0.563 |
| af3 naive ptm | 7 | 0.521 | 0.482 |
| af3 naive prot ptm | 7 | 0.521 | 0.482 |
| af3 reorder ranking | 8 | 0.520 | 0.402 |
| af3 nomsa frac disord | 7 | 0.510 | 0.606 |
| af3 reorder frac disord | 8 | 0.504 | 0.573 |
| esm2 reorder plddt | 8 | 0.499 | 0.311 |
| af3 reorder ptm | 8 | 0.498 | 0.394 |
| af3 reorder prot ptm | 8 | 0.498 | 0.394 |
| esm2 naive ptm | 4 | 0.475 | 0.320 |
| esm2 naive plddt | 4 | 0.471 | 0.279 |
| af3 nomsa ranking | 7 | 0.459 | 0.496 |
| af3 naive ranking | 7 | 0.433 | 0.501 |
| af3 nomsa ptm | 7 | 0.432 | 0.455 |
| af3 nomsa prot ptm | 7 | 0.432 | 0.455 |
| af3 naive frac disord | 7 | 0.368 | 0.515 |

Source labels are preserved. The number of proteins varies by readout. The mean gives equal weight to each covered protein. The two TM-score and RMSD rows refer to the wild-type comparison.

**Table S5. Inputs, outputs and supervision across nine settings.**

| Setting | Input to the model | Response | Labels |
|---|---|---|---|
| Cα only | Cα coordinates only | Direct scores | None |
| Cα + sequence | Cα coordinates and amino acid sequence | Direct scores | None |
| Backbone + sequence | Backbone atoms (N, Cα, C, O) and sequence | Direct scores | None |
| Heavy atoms + sequence | All heavy atoms and sequence | Direct scores | None |
| Cα + IDs | Cα coordinates, protein name and PDB ID | Direct scores | None |
| Unlabeled (standard) | Backbone and sequence | Code, ≤4 rounds | None |
| Unlabeled (high effort) | Backbone and sequence, higher reasoning effort | Code, ≤12 rounds | None |
| Labeled (one pass) | Backbone and sequence with labeled examples | Code, one pass | 8 proteins |
| Labeled (revisions) | Same labeled examples, plus execution feedback | Code, ≤12 rounds | 8 proteins |

Both labeled settings supply assay labels for the eight other proteins only. IDs denote the protein name and PDB identifier. All direct inputs were evaluated on a common panel of 18 configurations.

**Table S6. Overall ranking and endpoint leaders.**

| Rank | Model or feature | Setting | AUROC | Top-5 | AP lift | ρ | Mean rank |
|---|---|---|---|---|---|---|---|
| 1 | GPT-6.3-astra | Cα + IDs | 0.7722 | 1.374× | 1.724× | 0.4492 | 9.8 |
| 2 | Gemini 4 Carbon Low* | Cα + sequence | 0.7424 | 1.383× | 1.727× | 0.3960 | 10.0 |
| 3 | GPT-6-luna | Unlabeled (high effort) | 0.7181 | 1.429× | 1.639× | 0.3541 | 12.0 |
| 4 | Claude Fable 5.2 | Cα + sequence | 0.6891 | 1.445× | 1.663× | 0.3138 | 13.8 |
| 5 | GPT-6.3-astra | Heavy atoms + sequence | 0.6985 | 1.424× | 1.668× | 0.3194 | 14.0 |
| 6 | Gemini 4 Carbon Low* | Cα + IDs | 0.7316 | 1.349× | 1.692× | 0.3799 | 14.4 |
| 7 | AIDO-16B | Baseline | 0.7056 | 1.426× | 1.608× | 0.3320 | 14.8 |
| 8 | ESM2-650M-L32 | Baseline | 0.7263 | 1.359× | 1.612× | 0.3654 | 16.8 |
| 9 | GPT-6.3-astra | Backbone + sequence | 0.7246 | 1.332× | 1.609× | 0.3676 | 20.0 |
| 10 | Gemini 4 Neon Low* | Heavy atoms + sequence | 0.6669 | 1.472× | 1.609× | 0.2768 | 21.8 |
| 13 | SplitSeek | Baseline | 0.6503 | 1.522× | 1.644× | 0.2543 | 23.0 |
| 22 | CARP-640M | Baseline | 0.7904 | 1.148× | 1.782× | 0.4836 | 33.2 |
| 89 | GPT-6.1-terra | Heavy atoms + sequence | 0.5858 | 1.602× | 1.426× | 0.1484 | 91.0 |

The first ten entries and three comparators are shown among 210 entries. Rank is based on the mean rank across AUROC, top-five enrichment, AP lift and Spearman’s ρ. *The requested Gemini identity could not be verified.

**Table S7. Within-protein AUROC for the five largest datasets.**

| Setting | Model or feature | OYE1 | CHMO | Xylanase | Cutinase | GFPuv |
| --- | --- | --- | --- | --- | --- | --- |
| Baseline | Loop membership | 0.603 | 0.519 | 0.644 | 0.600 | 0.565 |
| Baseline | Relative solvent accessibility | 0.599 | 0.695 | 0.611 | 0.930 | 0.753 |
| Baseline | Conservation | 0.732 | 0.584 | 0.522 | 0.840 | 0.584 |
| Baseline | SplitSeek | 0.718 | 0.805 | 0.667 | 0.890 | 0.714 |
| Baseline | CARP-640M | 0.735 | 0.500 | 0.783 | 0.980 | 0.857 |
| Baseline | ESM2-650M-L32 | 0.637 | 0.500 | 0.656 | 0.710 | 0.909 |
| Cα only | Gemini 4 Hydrogen Medium* | 0.654 | 0.721 | 0.656 | 0.755 | 0.844 |
| Cα + sequence | Gemini 4 Carbon Low* | 0.609 | 0.805 | 0.703 | 0.975 | 0.890 |
| Backbone + sequence | GPT-6.3-astra | 0.624 | 0.721 | 0.736 | 0.940 | 0.883 |
| Heavy atoms + sequence | GPT-6.3-astra | 0.656 | 0.766 | 0.733 | 0.930 | 0.909 |
| Cα + IDs | GPT-6.3-astra | 0.611 | 0.682 | 0.619 | 0.930 | 0.883 |
| Unlabeled (standard) | GPT-6.1-terra | 0.668 | 0.679 | 0.661 | 0.685 | 0.857 |
| Unlabeled (high effort) | GPT-6-luna | 0.642 | 0.688 | 0.597 | 0.745 | 0.916 |
| Labeled (one pass) | GPT-6-sol | 0.589 | 0.688 | 0.650 | 0.700 | 0.792 |
| Labeled (revisions) | Claude Sonnet 5.5 | 0.588 | 0.692 | 0.600 | 0.870 | 0.805 |

Six fitted baselines and one representative configuration per setting. CHMO denotes 6ER9. *Unverified Gemini identity.

**Table S8. Within-protein AUROC for the remaining four datasets.**

| Setting | Model or feature | Superfolder GFP | Interleukin-1β | LOV2 | mCherry |
| --- | --- | --- | --- | --- | --- |
| Baseline | Loop membership | 0.375 | 0.500 | 0.500 | 0.500 |
| Baseline | Relative solvent accessibility | 0.542 | 0.650 | 0.375 | 0.167 |
| Baseline | Conservation | 0.417 | 0.350 | 0.000 | 0.333 |
| Baseline | SplitSeek | 0.333 | 0.600 | 0.625 | 0.500 |
| Baseline | CARP-640M | 0.625 | 0.800 | 1.000 | 0.833 |
| Baseline | ESM2-650M-L32 | 0.792 | 0.500 | 1.000 | 0.833 |
| Cα only | Gemini 4 Hydrogen Medium* | 0.708 | 0.525 | 0.625 | 0.667 |
| Cα + sequence | Gemini 4 Carbon Low* | 0.625 | 0.700 | 0.875 | 0.500 |
| Backbone + sequence | GPT-6.3-astra | 0.667 | 0.950 | 0.500 | 0.500 |
| Heavy atoms + sequence | GPT-6.3-astra | 0.667 | 1.000 | 0.625 | 0.000 |
| Cα + IDs | GPT-6.3-astra | 0.667 | 0.850 | 0.875 | 0.833 |
| Unlabeled (standard) | GPT-6.1-terra | 0.583 | 0.700 | 0.250 | 1.000 |
| Unlabeled (high effort) | GPT-6-luna | 0.708 | 0.750 | 0.750 | 0.667 |
| Labeled (one pass) | GPT-6-sol | 0.667 | 0.850 | 0.750 | 0.167 |
| Labeled (revisions) | Claude Sonnet 5.5 | 0.292 | 0.550 | 1.000 | 0.500 |

The same configurations as in Table S7 are shown. The four datasets contain 34 sites in total. *Unverified Gemini identity.

**Table S9. Mean AUROC by model family and input.**

| Setting | Output and round limit | Claude | GPT | Gemini |
|---|---|---|---|---|
| Cα only | One score per site | 0.5419 | 0.5938 | 0.6566 (4) |
| Cα + sequence | One score per site | 0.5705 | 0.6126 | 0.6714 (4) |
| Backbone + sequence | One score per site | 0.5783 | 0.6449 | 0.6668 (4) |
| Heavy atoms + sequence | One score per site | 0.5891 | 0.6243 | 0.6631 (4) |
| Cα + IDs | One score per site | 0.5731 | 0.6214 | 0.6675 (4) |
| Unlabeled (standard) | Program, ≤4 rounds | 0.5639 | 0.6075 | 0.6073 (1) |
| Unlabeled (high effort) | Program, ≤12 rounds | 0.6045 | 0.6451 | — |
| Labeled (one pass) | Program, one submission | 0.5661 | 0.6113 | — |
| Labeled (revisions) | Program, ≤12 rounds | 0.5974 | 0.5954 | 0.5721 (3) |

The Claude and GPT columns include six and eight configurations, respectively. Gemini sample sizes are in parentheses. A dash denotes no complete result.

**Table S10. Direct scoring across five input settings.**

| Configuration | Cα only | Cα + sequence | Backbone + sequence | Heavy atoms + sequence | Cα + IDs |
|---|---|---|---|---|---|
| Claude Fable 5.2 | 0.6385 | 0.6891 | 0.6620 | 0.6368 | 0.7224 |
| Claude Opus 5.5 | 0.6627 | 0.6467 | 0.5923 | 0.6247 | 0.6123 |
| Claude Sonnet 5 | 0.5708 | 0.5445 | 0.6209 | 0.5924 | 0.5539 |
| Claude Sonnet 5.5 | 0.4220 | 0.5598 | 0.5525 | 0.6027 | 0.5259 |
| Claude Opus 5 | 0.4374 | 0.5387 | 0.5448 | 0.5358 | 0.4978 |
| Claude Haiku 5.5 | 0.5200 | 0.4440 | 0.4973 | 0.5425 | 0.5264 |
| GPT-6.3-astra | 0.6434 | 0.6822 | 0.7246 | 0.6985 | 0.7722 |
| GPT-6.2-astra | 0.5797 | 0.6271 | 0.6777 | 0.6226 | 0.6298 |
| GPT-6.1-sol | 0.6121 | 0.6409 | 0.6767 | 0.6297 | 0.5626 |
| GPT-6-sol | 0.6192 | 0.6253 | 0.6720 | 0.6339 | 0.6204 |
| GPT-6.1-terra | 0.5184 | 0.6352 | 0.5929 | 0.5858 | 0.5909 |
| GPT-6.2-sol | 0.6273 | 0.6329 | 0.6100 | 0.6049 | 0.6296 |
| GPT-6-astra | 0.5969 | 0.5994 | 0.6072 | 0.6298 | 0.5926 |
| GPT-6-luna | 0.5537 | 0.4581 | 0.5981 | 0.5896 | 0.5731 |
| Gemini 4 Carbon Low* | 0.6683 | 0.7424 | 0.6971 | 0.7175 | 0.7316 |
| Gemini 4 Hydrogen Medium* | 0.6838 | 0.6370 | 0.6686 | 0.6463 | 0.6449 |
| Gemini 4 Hydrogen Low* | 0.6776 | 0.6301 | 0.6525 | 0.6218 | 0.6187 |
| Gemini 4 Neon Low* | 0.5969 | 0.6760 | 0.6491 | 0.6669 | 0.6748 |

Each entry is a mean AUROC across nine proteins. Only configurations with all five direct results are included. *Unverified Gemini identity.

**Table S11. AUROC of scoring programs under four evaluation settings.**

| Configuration | Unlabeled (standard) | Unlabeled (high effort) | Labeled (one pass) | Labeled (revisions) |
|---|---|---|---|---|
| Claude Fable 5.2 | 0.6037 | 0.5523 | 0.5755 | 0.5594 |
| Claude Opus 5.5 | 0.6295 | 0.6664 | 0.5691 | 0.6077 |
| Claude Sonnet 5 | 0.6113 | 0.5899 | 0.5509 | 0.5916 |
| Claude Sonnet 5.5 | 0.5906 | 0.6234 | 0.5681 | 0.6552 |
| Claude Opus 5 | 0.4291 | 0.5805 | 0.5953 | 0.6084 |
| Claude Haiku 5.5 | 0.5193 | 0.6145 | 0.5376 | 0.5621 |
| GPT-6.3-astra | 0.6561 | 0.7055 | 0.6291 | 0.6029 |
| GPT-6.2-astra | 0.6227 | 0.6102 | 0.6172 | 0.5951 |
| GPT-6.1-sol | 0.6214 | 0.6354 | 0.5967 | 0.5537 |
| GPT-6-sol | 0.5213 | 0.6369 | 0.6503 | 0.6285 |
| GPT-6.1-terra | 0.6759 | 0.6370 | 0.6180 | 0.5843 |
| GPT-6.2-sol | 0.5342 | 0.5883 | 0.5609 | 0.5903 |
| GPT-6-astra | 0.6214 | 0.6294 | 0.5772 | 0.5775 |
| GPT-6-luna | 0.6072 | 0.7181 | 0.6408 | 0.6307 |
| Gemini 4 Carbon Low* | — | — | — | — |
| Gemini 4 Hydrogen Medium* | — | — | — | — |
| Gemini 4 Hydrogen Low* | 0.6073 | — | — | — |
| Gemini 4 Neon Low* | — | — | — | — |
| Gemini 4 Carbon High* | — | — | — | 0.5931 |
| Gemini 4 Neon High* | — | — | — | 0.5789 |
| Gemini 4 Hydrogen High* | — | — | — | 0.5443 |

The model names are the requested configurations. A dash denotes no complete result. *Unverified Gemini identity. The high-effort Gemini configurations have results only for Labeled (revisions).

## Reading the protein-specific rankings

Tables S12–S20 order entries by AUROC for each protein. Ranks reflect ties at three decimal places. Each row gives a fitted feature or a language model with its evaluation setting (Table S5). A model may appear more than once. Further entries can tie the eighth score. Asterisks mark unverified Gemini identities and a dagger marks mixed routing.

**Table S12. AUROC for Old Yellow Enzyme 1 (1OYA).**

| Rank | Model or feature | Setting | AUROC |
|---|---|---|---|
| 1 | Claude Fable 5.2 | Cα + sequence | 0.735 |
| 1 | CARP-640M | Baseline | 0.735 |
| 3 | Conservation | Baseline | 0.732 |
| 4 | MSA-Transformer | Baseline | 0.726 |
| 5 | SplitSeek | Baseline | 0.718 |
| 5 | Claude Fable 5.2 | Backbone + sequence | 0.718 |
| 7 | Gemini 4 Neon Low* | Cα + sequence | 0.712 |
| 8 | ESM-C-600M | Baseline | 0.707 |

398 sites, 115 positive, 283 negative. With sequence and Cα coordinates, Claude Fable 5.2 matched CARP-640M to three decimals (0.735). Sequence conservation alone scored 0.732.

**Table S13. AUROC for Cyclohexanone monooxygenase (6ER9).**

| Rank | Model or feature | Setting | AUROC |
|---|---|---|---|
| 1 | Claude Sonnet 5.5 | Cα + sequence | 0.873 |
| 2 | Claude Opus 5.5† | Unlabeled (high effort) | 0.818 |
| 2 | SplitSeek-emb | Baseline | 0.818 |
| 4 | 1D+net+ESM-C-600M | Baseline | 0.812 |
| 4 | Claude Haiku 5.5 | Cα only | 0.812 |
| 6 | Claude Sonnet 5.5 | Heavy atoms + sequence | 0.805 |
| 6 | Gemini 4 Carbon Low* | Cα + sequence | 0.805 |
| 6 | SplitSeek | Baseline | 0.805 |

29 sites, 7 positive, 22 negative. Claude Sonnet 5.5 led with sequence and Cα coordinates (0.873). The strongest fitted baseline used SplitSeek embeddings (0.818).

**Table S14. AUROC for Endo-1,4-β-xylanase (1HV1).**

| Rank | Model or feature | Setting | AUROC |
|---|---|---|---|
| 1 | GPT-6-luna | Labeled (revisions) | 0.853 |
| 2 | ProtBERT | Baseline | 0.833 |
| 3 | GPT-6-luna | Backbone + sequence | 0.811 |
| 4 | ProtGPT2 | Baseline | 0.806 |
| 5 | CARP-640M | Baseline | 0.783 |
| 5 | AIDO-16B | Baseline | 0.783 |
| 7 | Claude Sonnet 5.5 | Unlabeled (standard) | 0.778 |
| 8 | Claude Sonnet 5 | Backbone + sequence | 0.764 |

28 sites, 18 positive, 10 negative. GPT-6-luna scored 0.853 after revising a program on eight labeled proteins. With sequence and backbone alone, it scored 0.811.

**Table S15. AUROC for Cutinase (LCC-ICCG).**

| Rank | Model or feature | Setting | AUROC |
| --- | --- | --- | --- |
| 1 | CARP-640M | Baseline | 0.980 |
| 2 | Gemini 4 Carbon Low* | Cα + sequence | 0.975 |
| 3 | 1D-stack+net | Baseline | 0.970 |
| 3 | 1D-stack | Baseline | 0.970 |
| 3 | SplitSeek-emb | Baseline | 0.970 |
| 6 | Claude Fable 5.2 | Heavy atoms + sequence | 0.965 |
| 7 | Gemini 4 Neon Low* | Backbone + sequence | 0.960 |
| 8 | Claude Fable 5.2 | Cα + sequence | 0.950 |

20 sites, 10 positive, 10 negative. CARP-640M scored 0.980 and Gemini 4 Carbon Low scored 0.975. The difference is small on a panel of 20 sites.

**Table S16. AUROC for GFPuv (6IR7).**

| Rank | Model or feature | Setting | AUROC |
| --- | --- | --- | --- |
| 1 | GPT-6.1-sol | Cα + sequence | 0.948 |
| 1 | ESM2-650M-L30 | Baseline | 0.948 |
| 3 | GPT-6-astra | Unlabeled (high effort) | 0.935 |
| 3 | GPT-6.1-sol | Backbone + sequence | 0.935 |
| 5 | GPT-6.2-astra | Labeled (one pass) | 0.922 |
| 6 | GPT-6.2-astra | Labeled (revisions) | 0.916 |
| 6 | GPT-6-luna | Unlabeled (high effort) | 0.916 |
| 8 | GPT-6.3-astra | Heavy atoms + sequence | 0.909 |

18 sites, 7 positive, 11 negative. GPT-6.1-sol and ESM2-650M-L30 both scored 0.948. Another baseline, ESM2-650M-L32, matched the eighth score of 0.909.

**Table S17. AUROC for Superfolder GFP (2B3P).**

| Rank | Model or feature | Setting | AUROC |
| --- | --- | --- | --- |
| 1 | ESM2-8M | Baseline | 1.000 |
| 2 | GPT-6-luna | Cα + IDs | 0.875 |
| 2 | Claude Sonnet 5.5 | Cα + sequence | 0.875 |
| 2 | ESM2-650M-L30 | Baseline | 0.875 |
| 5 | GPT-6-luna | Labeled (one pass) | 0.833 |
| 5 | Gemini 4 Hydrogen Medium* | Cα + IDs | 0.833 |
| 5 | ESM-C-600M | Baseline | 0.833 |
| 5 | GPT-6.2-sol | Cα + IDs | 0.833 |

14 sites, 12 positive, 2 negative. Only two of the 14 sites were negative. ESM2-8M ranked all 12 positive sites above both negatives.

**Table S18. AUROC for Interleukin-1β (9ILB).**

| Rank | Model or feature | Setting | AUROC |
| --- | --- | --- | --- |
| 1 | GPT-6.3-astra | Heavy atoms + sequence | 1.000 |
| 1 | GPT-6.2-astra | Cα + sequence | 1.000 |
| 1 | GPT-6-astra | Cα + sequence | 1.000 |
| 4 | GPT-6.2-astra | Heavy atoms + sequence | 0.950 |
| 4 | GPT-6-astra | Heavy atoms + sequence | 0.950 |
| 4 | GPT-6.3-astra | Backbone + sequence | 0.950 |
| 4 | GPT-6.2-astra | Backbone + sequence | 0.950 |
| 4 | GPT-6.1-sol | Cα + sequence | 0.950 |

9 sites, 4 positive, 5 negative. Three GPT configurations ranked every positive above every negative. The four positives and five negatives form only 20 pairs.

**Table S19. AUROC for LOV2 domain (5DJT).**

| Rank | Model or feature | Setting | AUROC |
| --- | --- | --- | --- |
| 1 | Claude Sonnet 5.5 | Labeled (revisions) | 1.000 |
| 1 | GPT-6.3-astra | Unlabeled (high effort) | 1.000 |
| 1 | GPT-6-luna | Labeled (one pass) | 1.000 |
| 1 | Claude Opus 5.5 | Unlabeled (standard) | 1.000 |
| 1 | Gemini 4 Neon Low* | Cα + IDs | 1.000 |
| 1 | Gemini 4 Carbon Low* | Cα + IDs | 1.000 |
| 1 | Gemini 4 Carbon Low* | Backbone + sequence | 1.000 |
| 1 | Claude Sonnet 5 | Backbone + sequence | 1.000 |

6 sites, 2 positive, 4 negative. All eight entries scored 1.000 on just eight positive–negative pairs. CARP-640M and ESM2-650M-L32 also scored 1.000. The source uses 5DJT for the LOV2 worksheet. The paper lists 5JDT [9].

**Table S20. AUROC for mCherry (2H5Q).**

| Rank | Model or feature | Setting | AUROC |
| --- | --- | --- | --- |
| 1 | GPT-6.1-terra | Unlabeled (standard) | 1.000 |
| 1 | Claude Fable 5.2 | Cα + IDs | 1.000 |
| 1 | GPT-6-sol | Backbone + sequence | 1.000 |
| 1 | GPT-6-sol | Cα only | 1.000 |
| 1 | xTrimoPGLM-1B | Baseline | 1.000 |
| 1 | UniRep | Baseline | 1.000 |
| 1 | ProGen2-large | Baseline | 1.000 |
| 1 | MSA-Transformer | Baseline | 1.000 |

5 sites, 2 positive, 3 negative. All eight entries scored 1.000. Two positives and three negatives yield only six pairs, too few to distinguish the leading models.